\documentclass[10pt,twocolumn,letterpaper]{article}

\usepackage{cvpr}              

\usepackage{graphicx, comment, xcolor}

\definecolor{cvprblue}{rgb}{0.21,0.49,0.74}
\usepackage[pagebackref,breaklinks,colorlinks,allcolors=cvprblue]{hyperref}

\def\paperID{21} 
\def\confName{CVPR}
\def\confYear{2026}

\title{FashionDraft: Resolving Structural Ambiguity in Text-To-Image Fashion Generation}

\author{
Santhosh V \\
TCS Research, Delhi \\
{\tt\small santhosh.v15@tcs.com}
\and
Arushi Jain \\
TCS Research, Delhi \\
{\tt\small j.arushi@tcs.com}
\and
Shubham Paliwal \\
TCS Research, Delhi \\
{\tt\small shubham.p3@tcs.com}
\and
Monika Sharma \\
TCS Research, Delhi \\
{\tt\small monika.sharma1@tcs.com}
}

\begin{document}
\maketitle
\begin{abstract}
Text prompts effectively specify semantic garment attributes such as category, fabric and style, yet remain inherently ambiguous with respect to spatial structure, silhouette and human pose which are key factors for photo‑realistic fashion image synthesis. In professional fashion design, such ambiguities are resolved through hand‑drawn sketches that explicitly encode structural intent prior to visual refinement. In contrast, existing text‑to‑image models fail to produce reliable sketch representations, often yielding colored illustrations, distorted anatomy or inconsistent silhouettes which limits their applicability in design workflows. We propose \textbf{FashionDraft}, a fully generative two‑stage framework that reinstates sketching as an explicit intermediate representation between text and photo‑realistic imagery. Given a textual description, FashionDraft first generates a structure‑consistent gray-scale fashion sketch and subsequently synthesizes a photo‑realistic garment image conditioned jointly on the text and the generated sketch. To this end, we introduce a diffusion‑based sketch generator fine‑tuned on a sketch‑specific dataset \textbf{FD‑Sketch} and trained with structure‑aware losses that enforce anatomical coherence and garment contour consistency. The generated sketches provide a strong structural prior that resolves text‑induced ambiguities and effectively guides downstream image synthesis. Extensive experiments demonstrate that FashionDraft significantly improves structural fidelity, anatomical correctness and visual realism compared to direct text‑to‑image baselines.

\end{abstract}    
\section{Introduction}
\label{sec:intro}

\begin{figure*}[t]
    \centering
    \includegraphics[width=0.9\textwidth]{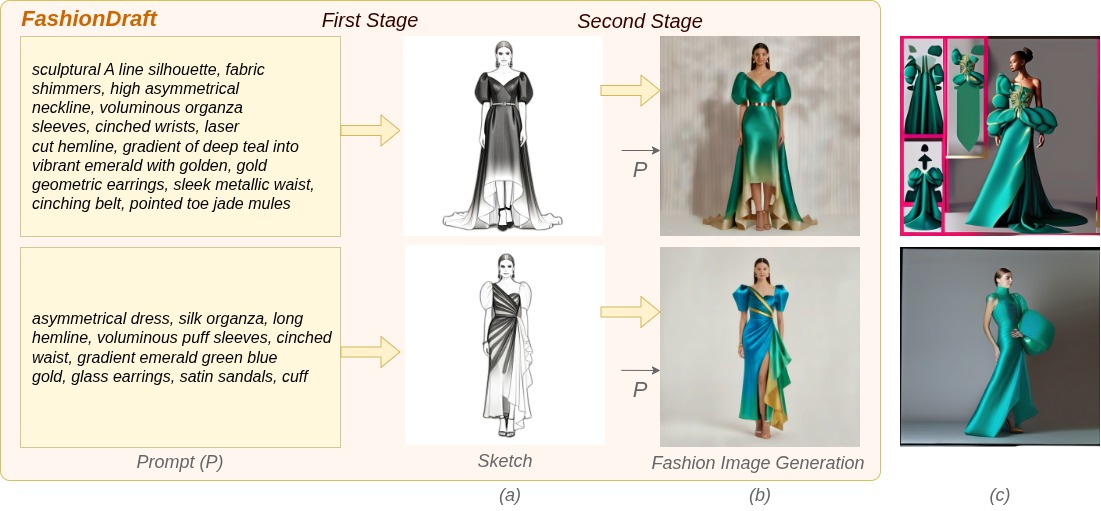}
    \caption{\small{Comparison between traditional text‑to‑image fashion model and our proposed \textbf{FashionDraft} pipeline. Given detailed fashion prompts \textbf{(left)}, standard text‑to‑image models frequently misinterpret structural cues, generate multiple inconsistent human figures, and fail to preserve garment silhouette, proportion, and construction details \textbf{(c)}. In contrast, FashionDraft first produces a sketch‑guided intermediate representation \textbf{(a)}, which enables accurate translation of prompt‑specified attributes such as silhouette, sleeve type, hemline, accessories, and overall outfit into high‑fidelity fashion renders \textbf{(b)}. Joint text‑and‑sketch conditioning enables \textit{FashionDraft} to more faithfully generate the intended design.}}
    \label{fig:fashiondraft_teasure}
\end{figure*}

The fashion design process typically begins with hand‑drawn sketches that encode silhouette, pose, and garment structure, allowing designers to reason about form and proportion independently of appearance attributes such as color, material, and texture.
Despite recent progress in generative artificial intelligence, most text‑to‑image models~\cite{rombach2022highresolutionimagesynthesislatent, saharia2022photorealistictexttoimagediffusionmodels, ramesh2022hierarchicaltextconditionalimagegeneration, nichol2022glidephotorealisticimagegeneration} bypass this sketch‑centric stage and attempt to synthesize photo‑realistic images directly from text. While such models can achieve high visual quality, text alone is inherently under‑specified with respect to spatial layout, human pose and garment geometry. Consequently, direct text‑to‑image generation often suffers from structural ambiguity, limited controllability and inconsistent anatomical and garment configurations, making it ill‑suited for design‑oriented applications. Prior work has shown that incorporating an explicit sketch‑based control signal~\cite{ZHANG2025104226, meng2022sdeditguidedimagesynthesis, zhang2023addingconditionalcontroltexttoimage, wang2021sketchgan} substantially improves robustness, enabling photo‑realistic image generation that better aligns semantic attributes from text with structural cues from sketches. However, manually producing such sketches by designers is time‑consuming and limits scalability. Motivated by the cost of manual sketching, we generate the required control input automatically by producing gray‑scale pencil fashion sketches from text. As the downstream task of generating photo‑realistic images conditioned on both text and sketch has been explored in prior art~\cite{zhang2023addingconditionalcontroltexttoimage, wang2023diffsketchingsketchcontrolimage, saharia2022paletteimagetoimagediffusionmodels}, we use an off‑the‑shelf sketch‑conditioned diffusion formulation for stage two, and concentrate on improving the fidelity and structural correctness of the generated sketches.

Recent diffusion‑based models have demonstrated impressive performance in synthesizing high‑quality images from text prompts~\cite{saharia2022photorealistictexttoimagediffusionmodels, ramesh2022hierarchicaltextconditionalimagegeneration}. However, when tasked with generating pencil‑style fashion sketches, these models exhibit fundamental limitations. Generated outputs frequently contain unintended color fills, painterly shading, or stylistic artifacts that deviate from the visual language of human‑drawn sketches. More critically, they struggle to maintain human body coherence, producing distorted anatomy, inconsistent limb proportions, duplicated torsos, or multiple overlapping figures (Figure~\ref{fig:fashiondraft_teasure}). 
These failures stem from missing explicit structural constraints and the dominance of photo‑realistic priors from large‑scale image training, producing sketches that lack structural reliability as intermediate design representations.

This gap exposes a fundamental limitation of current generative paradigms: while highly effective at synthesizing visually realistic imagery, they lack the capacity to produce abstract, structure‑focused representations that underpin human creative ideation. In fashion design, sketches are not low‑fidelity approximations of final images but deliberate abstractions that suppress texture and color in order to foreground silhouette, pose and garment geometry. Generating such representations, therefore, constitutes an objective that is fundamentally distinct from photo‑realistic image synthesis, prioritizing structural fidelity and semantic abstraction over visual realism.

In this work, we argue that sketch generation should be treated as a first‑class generative task rather than a by‑product of image synthesis. To this end, we propose a two‑stage pipeline named \textbf{FashionDraft} that mirrors human design workflows: given a textual description, the system first generates a monochrome, structure‑consistent fashion sketch, which is then used together with the original text as an explicit structural condition for photo‑realistic image generation. We analyze common failure modes of existing diffusion models in sketch generation, including color leakage, silhouette instability and anatomical distortion, and introduce a sketch‑focused diffusion training strategy that augments the standard mean‑squared error (MSE) objective with structure‑aware losses. These losses preserve global pose and fine‑grained garment contours while allowing stylistic variability characteristic of hand‑drawn sketches. The resulting sketches form an interpretable and controllable intermediate representation that reduces ambiguity in pose, silhouette and garment layout, leading to more faithful and controllable fashion image synthesis.


To summarize, our key contributions are as follows:
\begin{itemize}
    \item We propose \textbf{FashionDraft}, a two-stage text $\rightarrow$ sketch $\rightarrow$ image pipeline that mirrors human creative workflows and improves controllability and fidelity in fashion image synthesis.
    \item We introduce a diffusion-based text-to-sketch generation framework tailored to produce human-like, monochrome fashion sketches with consistent body proportions and garment structure.
    \item We develop structure‑aware loss functions for sketch generation that explicitly enforce global pose consistency and fine‑grained garment contours, reducing structural drift while maintaining stylistic variability characteristic of hand‑drawn sketches.
    \item We demonstrate the effectiveness of our FashionDraft via comprehensive qualitative and quantitative evaluations on a fashion sketch‑specific \textbf{FD-Sketch} dataset.
    \item We demonstrate that structure-aware sketch generation significantly enhances downstream photo-realistic garment synthesis when used as an explicit control input.
\end{itemize}
By reintroducing sketches as a central component of generative fashion design, our work bridges the gap between semantic intent and visual realism, offering a more interpretable, controllable, and artist-aligned approach to creative AI systems.

\section{Related Work}
\label{sec:relatedwork}
Prior work has shown that sketches and line drawings can encode both structural and semantic information in visual content~\cite{Chan2022LearningTG, Vinker2022CLIPasso}. Early sketch generation approaches relied on edge detection methods such as Canny~\cite{Canny1986} and learning‑based detectors including HED~\cite{Xie2015HolisticallyNestedED}, which transform images into contour representations~\cite{Li2019PhotoSketching}. While effective for outline extraction, these methods operate on existing images and do not generate sketches directly from conceptual descriptions. With the progress of deep learning, neural models have been proposed for sketch generation. For example, SketchRNN~\cite{Ha2017SketchRNN} demonstrated that sketches can be generated sequentially using learned stroke representations. Later works explored incorporating semantic guidance into the sketch generation process. Methods such as CLIPascene~\cite{Vinker2022CLIPascene} and CLIPasso~\cite{Vinker2022CLIPasso} utilize vision-language representations to guide the generation of sketches with different levels of abstraction.

Recent work has explored text‑guided sketch synthesis. Optimization‑based approaches such as CLIPDraw++~\cite{Mathur2023CLIPDrawPP} generate sketches by maximizing language–image similarity, while DiffSketcher~\cite{Xing2023DiffSketcher} employs diffusion models to synthesize sketches from textual descriptions. Other methods, including SketchAgent~\cite{Vinker2024SketchAgent} and Text‑to‑Sketch Generation with Multi‑Styles~\cite{Li2025TextSketch}, generate sketches sequentially from language instructions and support stylistic variation.


Despite these advances, most existing methods target generic objects or scene‑level sketches. In contrast, fashion sketch generation requires modeling fine‑grained garment attributes such as silhouette, sleeve length, and neckline geometry, which are essential for design‑oriented representations but remain under-explored in current text‑to‑sketch frameworks. In this work, we focus on text‑conditioned sketch synthesis for fashion, aiming to generate structurally precise sketches that reflect the conventions of professional fashion design drawings.

   
\section{Methodology: FashionDraft}
\label{sec:methodology}



\emph{FashionDraft} is a two‑stage fashion image generation pipeline, as illustrated in Figure~\ref{fig:fashiondraft_teasure}, that first synthesizes a gray‑scale pencil sketch from a textual prompt and subsequently uses both the text and the generated sketch as conditioning inputs to a text‑to‑image model for high‑resolution photo‑realistic fashion image synthesis. Given a fashion description, the sketch generation stage produces illustrations that resemble the hand‑drawn sketches commonly created by designers during early stages of the design process. The framework is built upon Stable Diffusion XL (SDXL)~\cite{podell2023sdxlimprovinglatentdiffusion}, a diffusion‑based generative model known for high‑quality image synthesis from natural language inputs.

Directly fine‑tuning the full SDXL model for fashion sketch generation is often impractical due to its scale, requiring training data and computational resources that are rarely available in domain‑specific settings.Under limited data, full fine‑tuning further increases overfitting risk, leading to memorization rather than generalization. To address these challenges, we adopt a parameter-efficient fine-tuning strategy based on Low-Rank Adaptation (LoRA)~\cite{hu2021loralowrankadaptationlarge}. LoRA freezes the original SDXL weights and introduces a small number of trainable low-rank matrices into selected layers of the network. This enables effective adaptation to the fashion-sketch domain while keeping the number of trainable parameters minimal, thereby improving training efficiency and reducing over-fitting without altering the underlying model architecture.


\subsection{Dataset Creation}
To construct our dataset, we first generated fashion images using text-to-image generation methods. For each prompt, the generated images were iteratively refined to ensure that all fine-grained attributes specified in the textual description such as garment type, silhouette and stylistic details were faithfully represented. Once validated, these images were converted into gray-scale pencil-style sketches using image-processing techniques designed to suppress color and texture while preserving structural contours.

Using this process, we curated \textbf{FD-Sketch}, a dataset of gray-scale fashion-sketches paired with textual prompts. The textual prompts were further refined to better suit the task of pencil sketch generation. Initially, prompt cleaning was performed using the LLaMA3-8B model to remove redundant or extraneous words while preserving essential garment attributes. Since the dataset is intended to support sketch generation rather than colored image synthesis, additional manual inspection was conducted to eliminate color-related terms, gradients or descriptors that could influence the generation process. To ensure compatibility with Stable Diffusion XL, prompt lengths were also constrained to the $77$-token limit. Following this refinement, the cleaned textual prompts were paired with their corresponding sketch images to form the final dataset used for training.


\subsection{Training Details}
The model was fine-tuned from the base SDXL checkpoint on a single NVIDIA V100 GPU with $32$GB of memory. Training was performed using the AdamW optimizer with a learning rate of $1\times10^{-4}$. Due to memory constraints, gradient accumulation was employed to achieve an effective batch size of 4. Fine-tuning was conducted for 7K steps at a resolution of $1024 \times 1024$ using Low-Rank Adaptation with a rank of $8$ and an alpha value of $16$.

For training, we adopt the standard denoising objective used in diffusion-based models such as Stable Diffusion XL. A clean latent representation $x_0$ is progressively corrupted by the addition of Gaussian noise following a predefined noise schedule. At a randomly sampled timestep $t$, the model is provided with the noisy latent $x_t$ along with the timestep and the text conditioning $c$, and is trained to predict the noise component added at that timestep. The training objective minimizes the mean squared error between the predicted noise and the ground-truth noise:
\begin{equation}
\mathcal{L}_{MSE} =
\mathbb{E}_{x_0,\epsilon,t}
\left[
\left\|
\epsilon -
\epsilon_{\theta}(x_t, t, c)
\right\|^2
\right]
\end{equation}
where $\epsilon$ is the added Gaussian noise and $\epsilon_{\theta}(x_t,t,c)$ is the noise predicted by the model. 

\begin{table*}[!h]
\centering
\caption{Ablation study comparing FID, CLIP similarity, Chamfer Distance (CD), and Silhouette Matching (SM) for SDXL models trained with standard diffusion loss $\mathcal{L}_{MSE}$ and augmented with the proposed Channel Variance Loss $\mathcal{L}_{CVL}$ and Silhouette Boundary Loss $\mathcal{L}_{SBL}$.}
\begin{tabular}{|c|c|c|c|c|c|c|}
\hline
& {\textbf{FID $\downarrow$}} & {\textbf{CLIP $\uparrow$}} & {\textbf{CD $\downarrow$}} & {\textbf{SM $\uparrow$}} \\
\hline
$\mathcal{L}_{MSE}$ & $101.70$ & $0.32$  & $24.59$ & $0.60$ \\
\hline
$\mathcal{L}_{MSE}+\mathcal{L}_{CVL}$ & $109.83$ & $0.31$ & $33.30$ &  $0.52$ \\
\hline
$\mathcal{L}_{MSE}+\mathcal{L}_{SBL}$ & $98.56$ &$0.32$&$25.84$&$0.59$  \\
\hline
$\mathcal{L}_{MSE}+\mathcal{L}_{CVL}+\mathcal{L}_{SBL}$ \textbf{(Ours)} & \textbf{83.40}  & \textbf{0.33} &  \textbf{23.86} & \textbf{0.61} \\
\hline
\end{tabular}
\label{tab:score}
\end{table*}
\begin{table*}[!htbp]
\centering
\caption{Ablation of attribute correctness in SDXL models trained with the standard diffusion loss ($\mathcal{L}_{MSE}$) on $100$ test samples and augmented with the proposed Channel Variance Loss ( $\mathcal{L}_{CVL}$) and Silhouette Boundary Loss ($\mathcal{L}_{SBL}$).}
\begin{tabular}{|c|c|c|c|c|c|c|}
\hline
& \textbf{Sleeves} & \textbf{Neckline} & \textbf{Hemline} & \textbf{Category} \\
\hline
$\mathcal{L}_{MSE}$ & $0.42$  & \textbf{0.72}  & $0.66$  & $0.92$ \\
\hline
$\mathcal{L}_{MSE}+\mathcal{L}_{CVL}$ & \textbf{0.48}  & $0.58$ & $0.64$ & $0.88$ \\
\hline
$\mathcal{L}_{MSE}+\mathcal{L}_{SBL}$ & $0.43$ & $0.58$ & $0.65$  & $0.91$ \\
\hline
$\mathcal{L}_{MSE}+\mathcal{L}_{CVL}+\mathcal{L}_{SBL}$ \textbf{(Ours)} & $0.42$ & $0.62$ & \textbf{0.67} & \textbf{0.93} \\
\hline
\end{tabular}
\label{tab:attribute_correctness}
\end{table*}
\begin{table*}[!htbp]
\centering
\caption{
Comparison between text‑only fine-tuned SDXL and the proposed (text + sketch)‑guided FashionDraft pipeline. When conditioned only on text, SDXL struggles to preserve structural consistency, resulting in degraded silhouette accuracy (higher CD) and reduced visual realism (higher FID). By incorporating a structure‑aware sketch as an explicit control signal, FashionDraft substantially improves photo‑realistic garment synthesis, achieving better silhouette alignment ($\uparrow$ SM), lower geometric error ($\downarrow$ CD), and improved image quality ($\downarrow$ FID). The fine-tuning is done on FD-Sketch dataset.
}
\begin{tabular}{|c|c|c|}
\hline
     & Standard Generation (Text-only) & FashionDraft (Text+Sketch Guided) \\ \hline
FID $\downarrow$ & 85.33 & \textbf{65.67} \\ \hline
CLIP $\uparrow$ & 0.33 & 0.33 \\ \hline
CD $\downarrow$ & 26.44 & \textbf{24.33}\\ \hline
SM $\uparrow$ & 0.44 & \textbf{0.58} \\ \hline
\end{tabular}
\label{tab:pipeline}
\end{table*}

\subsection{Silhouette Boundary Loss}
To enforce structural consistency between the generated sketch and the input-sketch, we introduce a silhouette boundary loss ($\mathcal{L}_{SBL}$). This loss encourages the model to preserve the outline and salient structural boundaries present in the sketch. Specifically, we compute an edge-based loss by extracting boundary information from both images using the Sobel operator and penalizing discrepancies between their resulting edge maps. Let $\hat{z}_0$ denote the predicted clean latent obtained from the denoising network. The corresponding decoded image is given as follows:
\begin{equation}
\hat{x}_0 = D(\hat{z}_0) \in \mathbb{R}^{H \times W \times C}
\end{equation}
where $D$ represents the VAE decoder. Next, we extract edge maps from both the generated image and the input sketch $S_k$ using the Sobel operator $G(\cdot)$. Hence, $\mathcal{L}_{SBL}$  is defined as the L2 distance between the corresponding edge maps:
\begin{equation}
\mathcal{L}_{SBL} =
\left\|
G(\hat{x}_0) -
G(S_k)
\right\|_2^2
\end{equation}
where $G(\cdot)$ denotes the Sobel edge extraction function. 
This loss term explicitly regularizes the generation process by penalizing deviations in boundary structure, thereby encouraging contour-level consistency with the input sketch.

\subsection{Channel Variance Loss}

To encourage the generated sketch to adhere to a gray-scale sketch aesthetic, we introduce a channel variance loss ($\mathcal{L}_{CVL}$). In pencil sketches, the RGB channels typically exhibit minimal variation, as the imagery is dominated by gray-scale intensities. However, during generation, the model may introduce undesired color discrepancies across channels. To mitigate this, the proposed loss penalizes large inter-channel differences, encouraging RGB alignment and suppressing color artifacts. This constraint biases the generation process toward gray-scale consistency, resulting in outputs that more closely resemble pencil sketches rather than colored images. Let $R$, $G$, and $B$ denote the three color channels of the generated image. Hence, $\mathcal{L}_{CVL}$ is computed by measuring the average absolute difference between each pair of channels and is defined as follows:
\begin{equation}
\mathcal{L}_{CVL} =
\text{mean} \left(
|R-G| + |G-B| + |B-R|
\right)
\end{equation}
We minimize this loss to encourage the model to produce images having similar intensity RGB channels.


\subsection{Final Training Objective}
The overall training objective combines the standard diffusion loss with the proposed structural and gray-scale constraints. The total loss is defined as:
\begin{equation}
\mathcal{L}_{total} =
\mathcal{L}_{MSE} +
\lambda_1 \mathcal{L}_{SBL} +
\lambda_2 \mathcal{L}_{CVL}
\end{equation}
where 
$\lambda_1$ and $\lambda_2$ control the contribution of the additional loss terms. In our experiments, both $\lambda_1$ and $\lambda_2$ are set to $0.1$ during training to balance structural consistency and gray-scale preservation without dominating the MSE objective.

\section{Experiments}
\label{sec:experiments}

\begin{figure*}[t]
    \centering
    \includegraphics[width=0.95\textwidth]{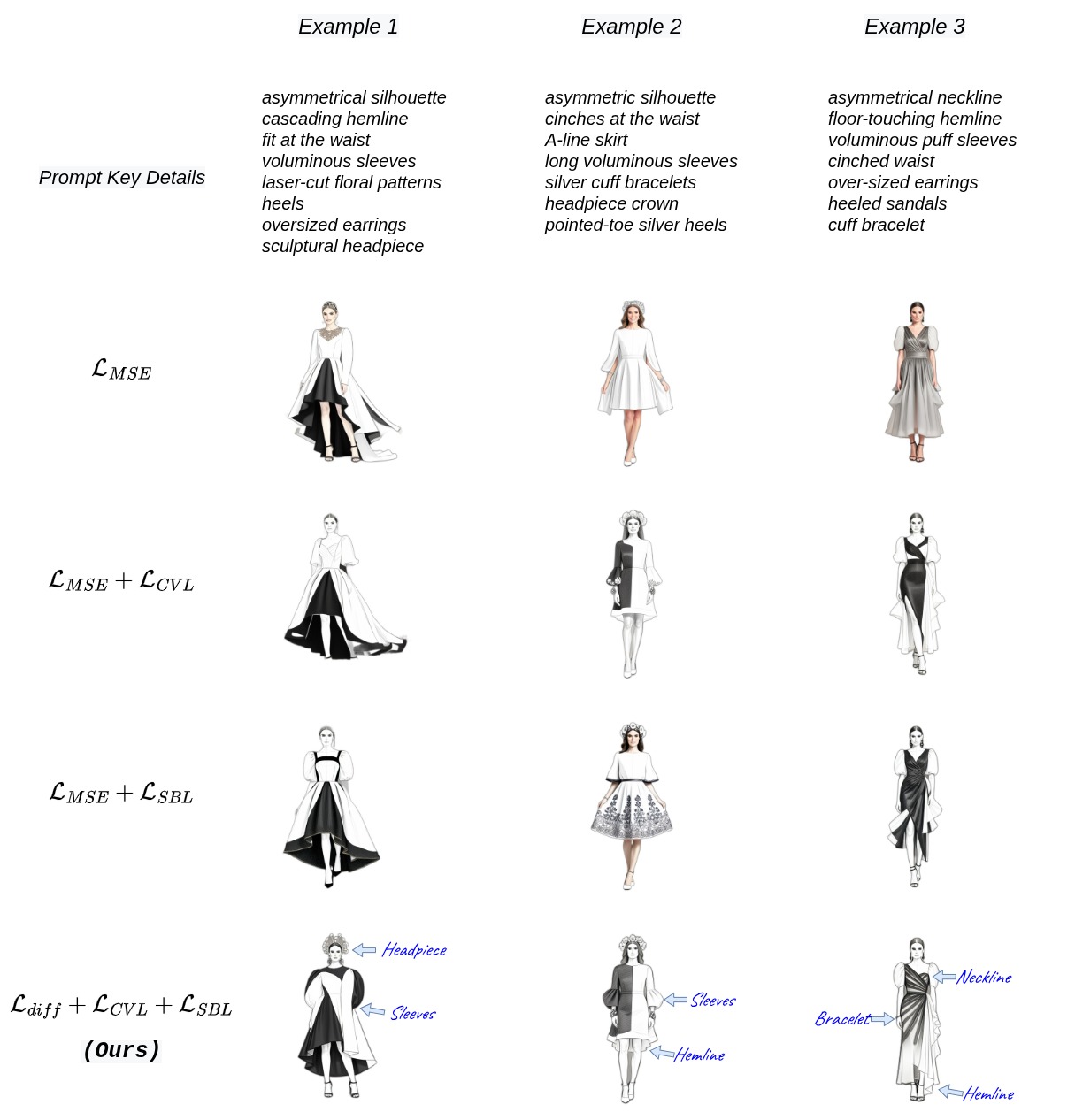}
    \caption{\small{Qualitative comparison of SDXL generation results under different training settings. Each column shows one prompt example, including structured key‑detail specifications. The baseline $\mathcal{L}_{MSE}$ model frequently misses fine‑grained attributes (e.g., sleeve, hemline, accessories) and often drifts from the intended sketch silhouette giving realistic colored image. Adding only $\mathcal{L}_{CVL}$ increases sketch style but does not improve structural coherence. Introducing $\mathcal{L}_{SBL}$ sharpens silhouette boundaries but still leaves attribute omissions. The full model trained with $\mathcal{L}_{MSE} + \mathcal{L}_{CVL} + \mathcal{L}_{SBL}$ consistently reflects prompt specified details - such as sleeve, hemline, neckline, accessories and preserves overall fashion silhouette fidelity across all examples.}}
    \label{fig:fashiondraft_result}
\end{figure*}

\begin{figure*}[t]
    \centering
    \includegraphics[width=0.95\textwidth]{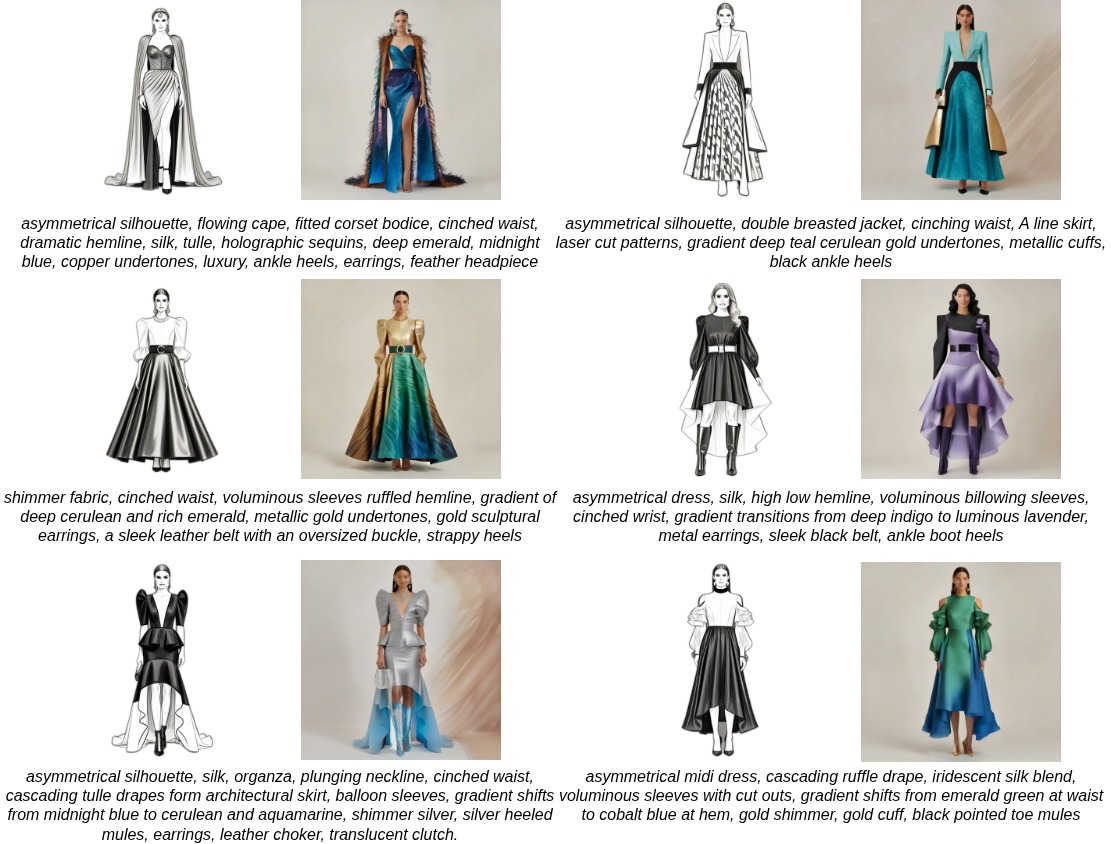}
    \caption{\small{Qualitative results from the end-to-end FashionDraft (text $\rightarrow$ sketch $\rightarrow$ image) pipeline. Given only a textual description, Stage‑1 produces a clean gray-scale fashion sketch capturing the intended silhouette, proportions, and garment construction details. Stage‑2 then synthesizes a photo-realistic image conditioned on both sketch and text. These examples highlight FashionDraft's ability to maintain structural fidelity - such as asymmetric cuts, layered hemlines, fabrics, and accessories while producing high‑quality final renders.}}
    \label{fig:fashiondraft_supplementary}
\end{figure*}

\subsection{Experimental Setup}
We fine-tune an SDXL-based model on images of size $1024 \times 1024$ using the standard Mean Squared Error (MSE) diffusion objective, augmented with two additional losses tailored for prompt-to-sketch generation. The silhouette boundary loss enforces preservation of garment structure and outlines, while the channel variance loss promotes consistency across RGB channels, encouraging the generated outputs to adhere to a gray-scale pencil-sketch appearance. 


\subsection{Evaluation Metrics}
The main objective of this paper is to automatically generate a gray-scale pencil-sketch of a fashion outfit given a textual description. Hence,
we evaluate the generated sketches using both perceptual and structure-based metrics on \textbf{FD-Sketch test dataset} consisting of $500$ fashion prompts with corresponding pencil-sketches. Fréchet Inception Distance (FID) \cite{heusel2018_fid} measures the similarity between the distribution of generated fashion-sketches and real ground-truth sketches, where lower values indicate better visual quality. CLIP \cite{hessel2022_clipscore} similarity evaluates the semantic alignment between the generated sketches and the input textual descriptions. To measure geometric similarity, we compute Chamfer Distance (CD) \cite{chamferdistance} between contour points extracted from generated and reference sketches. In addition, we evaluate silhouette matching (SM) by measuring the degree of overlap between the silhouette of the generated sketch and that of the reference sketch, which reflects how accurately the generated sketch preserves the overall garment shape and boundary.

\subsection{Results}
To analyze the contribution of each loss component, we conduct an ablation study using different combinations of losses as shown in Table~\ref{tab:score}. The joint loss $\mathcal{L}_{MSE}+\mathcal{L}_{CVL}+\mathcal{L}_{SBL}$ achieves the best score on all metrics FID $83.40$ ($-18.0\%$), CLIP $0.33$ ($+3.1\%$), CD $23.86$ ($-3.0\%$), and SM $0.61$ ($+1.7\%$) relative to $\mathcal{L}_{MSE}$. In contrast, $\mathcal{L}_{CVL}$ alone degrades performance across all metrics (e.g., CD +35.4\%), while $\mathcal{L}_{SBL}$ alone partially improves perceptual quality (FID -3.1\%) but not geometry (CD +5.1\%). These results indicate that CVL and SBL are complementary: CVL's channel regularization and SBL's boundary constraints together yield improvements in realism, semantic alignment, geometric fidelity and silhouette accuracy. Training with the MSE loss alone yields colored, visually realistic outputs that lack key sketch characteristics. Incorporating the channel variance loss promotes gray-scale consistency, resulting in images that better resemble sketch-style renderings, while the silhouette boundary loss enhances the preservation of garment structure and outlines. When combined, all three losses enable the model to generate sketches that more faithfully capture garment geometry while maintaining the appearance of pencil-drawn illustrations.

To conduct a more detailed analysis of garment, we conducted attribute correctness ablation on combination of our losses on $100$ test-samples, as shown in Table ~\ref{tab:attribute_correctness}. FashionCLIP~\cite{chia2023contrastivelanguagevisionlearning} measures semantic similarity between generated sketches and fashion category descriptions, while DINOv2 \cite{oquab2024dinov2learningrobustvisual} extracts visual features to analyze structural attributes such as hemline characteristics. Although these models are primarily designed for color images, we apply them to sketch-like outputs to obtain approximate feature representations for analyzing garment properties. On the macro‑average, $\mathcal{L}_{MSE}$ attains the highest score ($0.68$ vs. $0.66$ for $\mathcal{L}_{MSE}+\mathcal{L}_{CVL}+\mathcal{L}_{SBL}$). However, the joint‑loss model achieves the best Hemline accuracy (0.67) and ties for the best Category accuracy (0.93). These results indicate that $\mathcal{L}_{CVL}$ and $\mathcal{L}_{SBL}$ together improve application‑relevant utility while maintaining competitive performance on other attributes. Further, Figure~\ref{fig:fashiondraft_result} presents qualitative results illustrating the pencil‑style sketches generated by our proposed method.

Finally, Table~\ref{tab:pipeline} reports quantitative comparison between the fine-tuned text-conditioned SDXL model and our proposed (text + sketch)-guided FashionDraft pipeline. 
It is evident that FashionDraft achieves substantially higher structural and visual fidelity, with a markedly lower FID (65.67 vs. 85.33) and improved geometric alignment as reflected by reduced Chamfer Distance and higher Silhouette Matching. Notably, CLIP scores remain comparable across methods, indicating that semantic alignment with the text prompt is preserved while structural accuracy is significantly enhanced. Qualitative results illustrating these improvements are shown in Figure~\ref{fig:fashiondraft_supplementary}.

\section{Conclusion and Future Work}
\label{sec:conclusion}

In this work, we investigated text‑conditioned fashion sketch generation using a fine‑tuned SDXL framework. By augmenting the standard mean squared error (MSE) objective with a silhouette boundary loss and a channel variance loss, our approach improves structural consistency and encourages sketch‑like, monochrome outputs while preserving garment shape and layout. The proposed framework enables rapid visualization of fashion concepts directly from textual descriptions, offering practical support for early‑stage design ideation.

Despite these advances, the generated sketches do not yet fully capture the nuanced stroke patterns and fine‑grained textures of hand‑drawn pencil illustrations, and attribute control for precise text alignment remains limited. Moreover, quantitative evaluation of sketch generation is challenging, as most existing metrics and pre‑trained models are designed for colored, photo‑realistic images rather than abstract sketches. Future work will focus on improving stroke‑level realism, incorporating attention-guided fine-grained attribute control and developing evaluation protocols tailored to sketch‑based generative models.
{
    \small
    \bibliographystyle{ieeenat_fullname}

    \bibliography{main}
}


\end{document}